%% file: main.tex
\documentclass{article}
\ifdefined\pdfpagewidth\else\newdimen\pdfpagewidth\newdimen\pdfpageheight\fi
\ifdefined\def\pdfinfo#1{}\fi
\usepackage{ijcai27}
\ifdefined\XeTeXrevision\usepackage[T1]{fontenc}\fi 
\usepackage{times}
\usepackage{soul}
\usepackage{url}
\usepackage[hidelinks]{hyperref}
\usepackage[utf8]{inputenc}
\usepackage[small]{caption}
\usepackage{graphicx}
\usepackage{amsmath}
\usepackage{amssymb}
\usepackage{amsthm}
\usepackage{booktabs}
\usepackage{multirow}
\usepackage{xcolor}
\usepackage{tikz}
\usetikzlibrary{positioning,arrows.meta,fit,backgrounds,calc}
\usepackage{comment}

\input{figures/qual_macros.tex}

\newcommand{\todo}[1]{\textcolor{red}{[TODO: #1]}}
\newcommand{\ours}{IGLOO} 

\DeclareRobustCommand{\snowflake}{\tikz[baseline=-0.55ex, scale=0.6, blue!60!black, line width=0.45pt, line cap=round]{%
  \foreach \a in {90,150,...,450}{\draw (0,0) -- (\a:0.2);
    \draw ($(\a:0.12)$) -- ++(\a+40:0.065); \draw ($(\a:0.12)$) -- ++(\a-40:0.065);}}}

\title{What from Tokens, Where from Pixels: A Lightweight Image-Guided \\ Segmentation Head for Geospatial Foundation Models}

\author{
    Giuseppe Guarino$^1$\and
    Cássio F. Dantas$^{1,2}$\and
    Roberto Interdonato$^{1,3}$\and \\
    Raffaele Gaetano$^{1,3}$\and
    Matteo Ciotola$^4$\and
    Dino Ienco$^{1,2}$
    \affiliations
    \small
    $^1$Inria, EVERGREEN, Univ. of Montpellier, Montpellier, France\\
    $^2$INRAE, UMR TETIS, Univ. of Montpellier, Montpellier, France \\
    $^3$CIRAD, UMR TETIS, Univ. of Montpellier. Montpellier, France \\
    $^4$Department of Electrical Engineering and Information Technology, Univ. Federico II, Naples, Italy \\
}

\begin{document}

\maketitle

\begin{abstract}
Geospatial foundation models (GFMs) are increasingly used for semantic segmentation of satellite imagery, where labels are scarce and expensive. However, the standard segmentation heads decode from the encoder tokens alone, which are 8 to 32 times coarser than the input, and recover the input resolution by interpolation, so that class boundaries are placed at the token scale rather than at the pixel scale. To address this, we propose \ours{}, a lightweight image-guided segmentation head that follows a simple division of labour: \emph{what} is in a region is read from the encoder tokens, \emph{where} its boundaries lie is read from the pixels. Specifically, a thin convolutional branch extracts multi-scale detail from all spectral bands of the input, including those the encoder never saw during pre-training. A gated decoder then fuses the projected encoder features with this detail at every scale down to the input resolution, where every pixel is classified without interpolating logits. Extensive experiments on seven multispectral datasets with five GFMs that differ in pre-training strategy, input bands and patch size demonstrate that \ours{} achieves, on average, the best mIoU and boundary IoU with every GFM, outperforming both feature-only and image-aware heads, with 34$\times$ fewer parameters than the standard UPerNet head. The code is available at https://github.com/giu-guarino/IGLOO.
\end{abstract}
\begin{figure}[!t]
\centering
\includegraphics[width=\columnwidth]{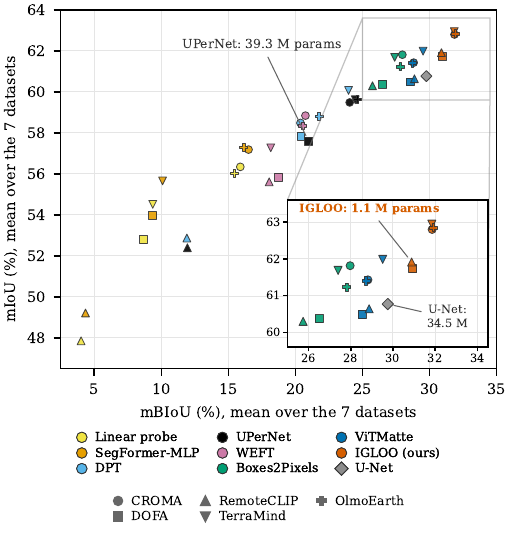}
\caption{Test mIoU vs.\ boundary IoU (mBIoU) of segmentation heads on five GFMs, averaged over seven multispectral satellite datasets (colour: head; marker: GFM). With 1.1\,M parameters, \ours{} is the best head on both metrics with every GFM. 
}
\label{fig:scatter}
\end{figure}

\section{Introduction}

Semantic segmentation of satellite imagery is a fundamental task in Earth observation, which assigns a class to every pixel and supports applications such as land cover monitoring, flood mapping, agricultural management and wildfire assessment. Since pixel-level annotation of multispectral imagery is slow, costly and often requires expert knowledge, Geospatial Foundation Models (GFMs) have become an attractive alternative: an encoder pre-trained once on large unlabelled archives is reused across many downstream tasks, and only a task-specific head is trained on the few available labels~\cite{hong2026survey}. Following this practice, recent benchmarks evaluate dozens of GFMs under a common protocol in which the encoder is kept frozen, so that every model is compared through the same trainable head~\cite{pangaea,geoevalharness}.

The quality of the segmentation map, however, also depends on the head. Almost all GFMs are plain Vision Transformers~\cite{vit}, whose tokens summarise blocks of $8\times8$ to $32\times32$ pixels, i.e., 80 to 320\,m at the 10\,m resolution of Sentinel-2. The standard head, UPerNet~\cite{upernet} as used in PANGAEA~\cite{pangaea}, decodes from these tokens, predicts at 1/4 of the input resolution and recovers the rest by bilinear interpolation; lighter alternatives such as linear probes, SegFormer's MLP~\cite{segformer} and DPT~\cite{dpt} follow the same principle. All of them decode from the encoder features alone and never see the input image. 
In these benchmarks, GFMs struggle with small objects and fine boundaries~\cite{geofmvhr}, can be outperformed by a U-Net trained from scratch~\cite{cryobench}, and swapping one feature-only head for another changes little~\cite{geoevalharness}.

We argue that this limitation lies not in how the features are decoded, but in where the decision is taken and in which information reaches it. Even perfect semantics cannot place boundaries once the decision is taken at low resolution: an oracle that knows the reference labels but predicts at 1/4 of the input resolution, as UPerNet does, still labels the interior of most regions correctly, yet misplaces a large part of their boundaries, and the loss grows quickly as the decision approaches the token grid (Section~\ref{sec:oracle}). The missing information is, however, available in the input image itself, at full resolution, and often more clearly in spectral bands that the encoder never received, such as the near- and short-wave infrared bands that separate water, vegetation and burned areas~\cite{ndwi,nbr}.

Using the image to guide a decoder has been explored for image matting~\cite{vitmatte}, box-supervised defect segmentation~\cite{boxes2pixels} and optical remote sensing object segmentation~\cite{weft}. However, these designs face two challenges when transferred to GFMs. First, they are built around a single family of pre-trained encoders that is fine-tuned or adapted to the task, which makes training far more costly than training a head alone. Second, they either fuse image detail at an intermediate resolution and still interpolate their predictions, or inject image features at the token resolution, so that the final decision does not benefit from the full-resolution detail.

To address these challenges, we propose \ours{} (\emph{Image-Guided Lightweight Overlay for Off-the-shelf models}), a lightweight segmentation head that takes \emph{what} from the tokens and \emph{where} from the pixels. Inspired by the skip connections of U-Net~\cite{unet}, \ours{} pairs the pre-trained encoder with a thin convolutional branch that extracts multi-scale detail from all spectral bands of the input. Specifically, the encoder features are projected to a few channels at token resolution before being upsampled, so that they are never processed at high resolution. A decoder then descends from 1/8 to the input resolution, and at each scale a semantic gate decides, per pixel and per channel, how much image detail to let through. The final classifier operates at full resolution, so no prediction is ever interpolated, and the whole head remains much lighter than the standard decoders.

We evaluate \ours{} on seven multispectral datasets spanning land cover, floods, field boundaries, burn scars, crops and clouds, with five GFMs that differ in pre-training strategy, input bands and patch size, under a common protocol with five seeds. For comparability with the benchmarks above, the encoders are kept frozen, so that all heads receive the same features. We compare \ours{} with four feature-only heads, including UPerNet, three image-aware decoders adapted to GFMs, and a U-Net trained from scratch. On average, \ours{} achieves the best mIoU and boundary IoU regardless of the underlying GFM (Figure~\ref{fig:scatter}), and matches or exceeds the image-aware decoders at a fraction of their cost.

Our contributions 
can be summarised as follows:
\begin{itemize}
    \item We propose \ours{}, to the best of our knowledge the first image-guided segmentation head for GFMs tailored to multispectral satellite imagery, which takes the semantics from the encoder and the geometry from the input image, and decides at the input resolution.
    \item We design a gated multi-scale fusion in which the encoder semantics control how much image detail reaches each pixel, and we show, with an oracle analysis and ablations, that the resolution of the final decision, rather than 
    the decoder capacity, determines boundary quality.
    \item Extensive experiments on seven datasets and five GFMs, that differ in pre-training strategy, show that \ours{} improves UPerNet's boundary IoU on every dataset, with 34$\times$ fewer parameters and about 40$\times$ fewer FLOPs, and matches or exceeds recent image-aware decoders at a fraction of their cost. We further find that image guidance strongly narrows the gap between GFMs, suggesting that, with feature-only heads, benchmark scores partly reflect the token footprint and input bands of an encoder rather than the quality of its representations.
\end{itemize}
\section{Related Work}

\paragraph{Geospatial foundation models.}
GFMs have evolved from single-modality to multimodal
pre-training~\cite{hong2026survey}. CROMA~\cite{croma} combines contrastive and
masked-autoencoding objectives on radar and optical data; DOFA~\cite{dofa}
conditions its patch embedding on the wavelengths of the input bands;
RemoteCLIP~\cite{remoteclip} aligns RGB images with text; TerraMind~\cite{terramind}
is an any-to-any generative model over many modalities; and OlmoEarth~\cite{olmoearth,olmoearth13}
is a recent multimodal family. These models are increasingly compared on common
benchmarks~\cite{pangaea,geoevalharness}, which show that they remain weak on fine
structures~\cite{cryobench,geofmvhr}. Rather than proposing a new encoder, we
redesign the segmentation head.

\paragraph{Segmentation heads for GFMs.}
UPerNet~\cite{upernet} fuses the stages of a hierarchical backbone with a pyramid
pooling module and a feature pyramid network, predicts logits at 1/4 of the input
resolution, and upsamples them bilinearly. For plain Vision Transformers it is used
on top of a neck that turns the single-resolution token map into a pseudo-pyramid by
deconvolution and pooling~\cite{beit,mae,vitdet}, and this recipe became the standard
for GFMs: PANGAEA~\cite{pangaea} and geo-eval-harness~\cite{geoevalharness}, which
compares 100 models, both use it. Lighter alternatives include linear probes,
SegFormer's all-MLP head~\cite{segformer} and DPT~\cite{dpt}, which decodes up to 1/2.
On a plain ViT, all these heads share the same limitation: their finer levels are interpolated or deconvolved from the tokens, so they carry no information below the token scale, and the input image is never seen. Accordingly, swapping UPerNet for a U-Net decoder changes mIoU by only 0.4 points on average~\cite{geoevalharness}. In contrast, \ours{} builds its finer levels from the input image itself, with all its spectral bands, and takes the final decision at the input resolution instead of interpolating it.

\paragraph{Image-aware decoders.}
Shallow image paths that recover spatial detail have a long history in networks
trained from scratch or fully fine-tuned: U-Net~\cite{unet}, BiSeNet's spatial
path~\cite{bisenet}, the deep guided filter~\cite{dgf} and the spatial prior module
of ViT-Adapter~\cite{vitadapter}; PointRend~\cite{pointrend} instead refines
uncertain points with fine-grained backbone features. More recent designs pair a
shallow image branch with a large pre-trained encoder, usually adapted to the
task: ViTMatte~\cite{vitmatte} adds a detail-capture CNN to a fine-tuned plain ViT
for image matting, Boxes2Pixels~\cite{boxes2pixels} fuses a detail branch with
partially tuned DINOv2 features at 1/4 resolution for weakly supervised defect
segmentation, SAM2-UNeXT~\cite{sam2unext} adapts SAM2 and decodes up to 1/2,
Exemplar~\cite{exemplar} reads classical filter responses with a linear model for
few-shot biomedical segmentation, and, in remote sensing, WEFT~\cite{weft} uses
wavelet experts to guide the fine-tuning of a large encoder for object
segmentation. 
Different from these works, \ours{} targets multispectral GFMs at decametric resolution, where the token footprint is largest, and (i) does not require adapting the encoder and can be placed on top of ViT-based GFMs with different pre-training strategies, input bands and patch sizes, (ii) fuses image detail at every scale down to 1/1 under a semantic gate, so that the final decision, rather than a feature map, is computed at the input resolution, and (iii) feeds the image branch with all spectral bands, including those the encoder does not receive.


\section{The Cost of a Low-Resolution Decision}\label{sec:oracle}

Heads for ViT encoders predict at a reduced resolution and interpolate their logits. 
Before designing a head, we measure how much is lost by deciding at low resolution
alone, independently of any model.

\begin{figure}[t]
\centering
\includegraphics[width=\columnwidth]{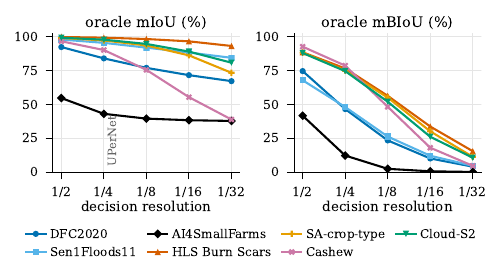}
\caption{Test mIoU and mBIoU of an oracle that knows the
reference labels but decides at 1/$f$ of the input resolution, on the seven
datasets of Table~\ref{tab:datasets}. Same test images, metrics and boundary
width as Table~\ref{tab:main}. The dashed line indicates where UPerNet decides.}
\label{fig:oracle}
\end{figure}

\paragraph{Boundary metric.} Besides the mean intersection over union (mIoU), we
use the mean boundary IoU (mBIoU)~\cite{boundaryiou}. For class $c$, let $B_d(M)$
be the pixels of a mask $M$ within distance $d$ of its contour; then
$\mathrm{BIoU}_c=|B_d(P_c)\cap B_d(G_c)|/|B_d(P_c)\cup B_d(G_c)|$, with $P_c$, $G_c$
the predicted and reference masks, intersections and unions accumulated over the test
set, and mBIoU the mean over classes. We use $d=3$ pixels (30\,m at 10\,m GSD; image
borders are not boundaries). The mIoU is dominated by the interior of large regions,
where a coarse prediction is already correct; the mBIoU scores only where the class
changes, i.e., the extent of a flood, the perimeter of a burn scar or the outline of a field.

\paragraph{Resolution oracle.} We build an oracle that knows the reference labels
but decides at $1/f$ of the input resolution: its class scores are the class
fractions in each $f\times f$ block, upsampled bilinearly and arg-maxed, as
UPerNet does with its logits at 1/4. Since its semantics are perfect, any loss is
due to the decision resolution alone. On the seven datasets of our study
(Table~\ref{tab:datasets}, Section~\ref{sec:setup}), Figure~\ref{fig:oracle} reveals
a clear asymmetry. At 1/4, i.e., 40\,m blocks at the 10\,m resolution of Sentinel-2,
the oracle keeps 86.7\% mIoU on average but only 58.8\% mBIoU, and on every dataset
it loses more in mBIoU than in mIoU. Towards the token grid of plain ViTs (1/8 to
1/32), the mBIoU nearly vanishes. In other words, perfect semantics at low resolution
can fill regions, but cannot place their boundaries. A better head must therefore take
its decision at the input resolution, using the information that the tokens do not
carry: the image itself.

\section{Methodology}\label{sec:method}

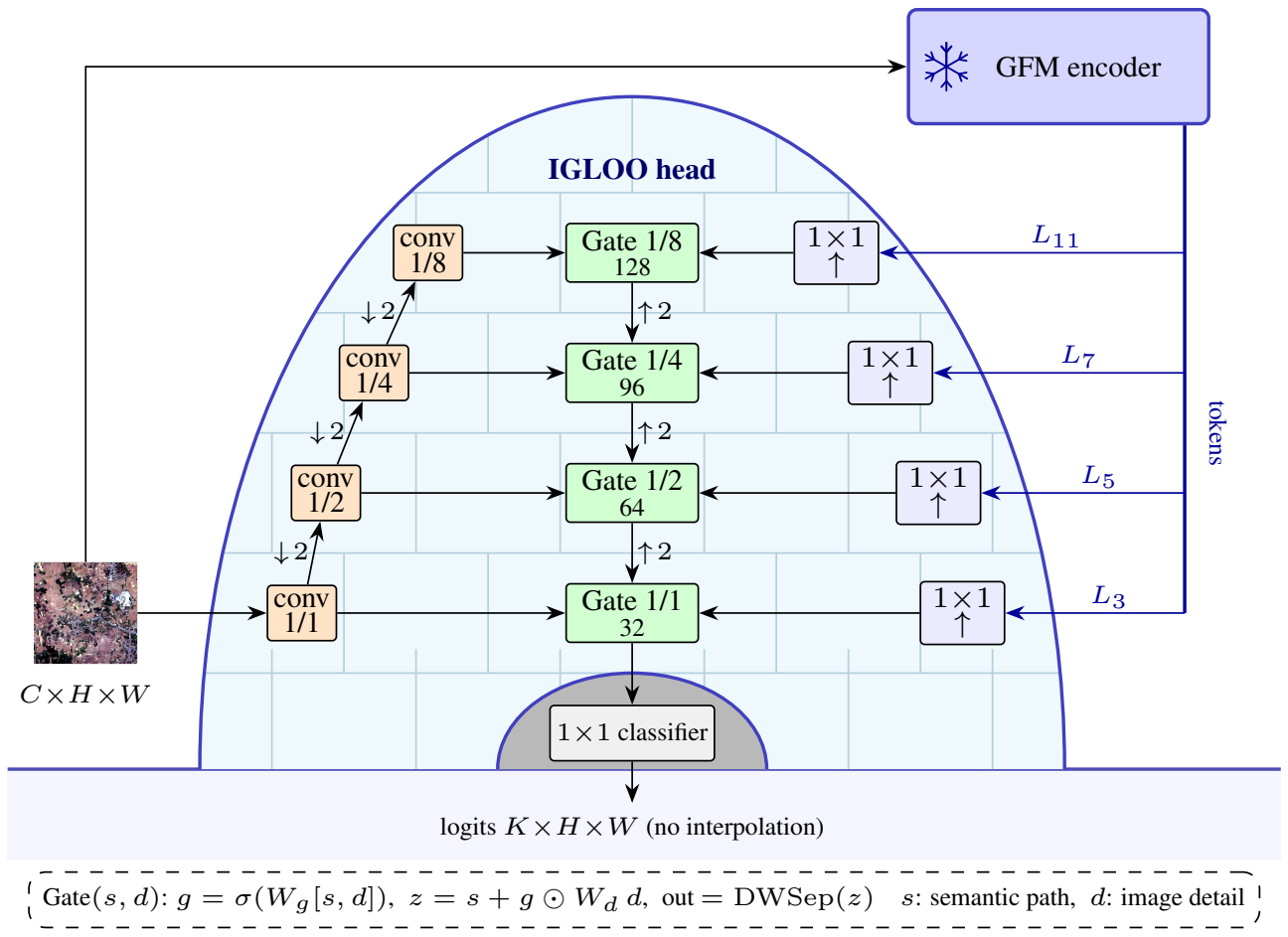
\begin{figure}[t]
\centering
\resizebox{\columnwidth}{!}{%
\input{figures/method_sep}}
\caption{Overall architecture of \ours{}:
A thin multi-band CNN climbs the left side from 1/1 to 1/8 (orange, image detail $d$); the frozen encoder (\snowflake) provides the semantics (blue): channel projections of its tokens ($1{\times}1$) are applied at token resolution, then upsampled bilinearly ($\uparrow$). Semantic gates (green; number: channels, shared by the image branch at the same scale) fuse the two paths while descending from 1/8 to 1/1; $\uparrow\!2$: bilinear upsampling by 2, $\downarrow\!2$: stride-2 block. In the gate, $[\cdot,\cdot]$ is channel concatenation, $\sigma$ the sigmoid and $\odot$ the element-wise product. The class of every pixel is decided at full resolution, without interpolating logits ($K$ classes).}
\label{fig:method}
\end{figure}
\subsection{Problem Formulation}\label{sec:problem}
Let $x\in\mathbb{R}^{C\times H\times W}$ be an image with $C$ spectral bands,
height $H$ and width $W$, and $y\in\{1,\dots,K\}^{H\times W}$ its label map over
$K$ classes. A pre-trained ViT encoder $E_\phi$ with patch size
$p$ receives the subset $x_E$ of bands it was pre-trained on and returns token
maps $L_k\in\mathbb{R}^{D\times H/p\times W/p}$, where $L_k$ is the output of
block $k$ and $D$ the token embedding dimension. A segmentation head $h_\theta$
maps them to class logits $\hat{Y}\in\mathbb{R}^{K\times H\times W}$ and is trained on the labelled data:
\begin{equation}
\min_{\theta}\; \sum_{(x,y)} \ell\big(h_\theta(x, E_\phi(x_E)),\, y\big),
\label{eq:objective}
\end{equation}
where $\ell$ is the per-pixel segmentation loss. The encoder parameters $\phi$ can either be kept frozen, as in the protocol
of GFM benchmarks, or trained jointly with the head. Standard
heads use the tokens only, $\hat{Y}=\mathrm{Up}\big(g_\theta(E_\phi(x_E))\big)$,
where $g_\theta$ predicts at a reduced resolution and $\mathrm{Up}$ is bilinear
interpolation. \ours{} also reads the image, $h_\theta(x, E_\phi(x_E))$, and
computes $\hat{Y}$ directly at $H\times W$.

\subsection{Overview}
Figure~\ref{fig:method} illustrates the \ours{} scheme.
A thin convolutional branch climbs from the input image, with all its
$C$ bands, from full resolution down to 1/8; the encoder sits on top and
provides the semantics at several depths; a decoder then descends from 1/8 back to
the input resolution, fusing semantics and image detail at each scale, and
classifies every pixel there. The head consists of three components: (i) a
semantic branch that reads and compresses the frozen features, (ii) an image branch
that extracts multi-scale detail from the input, and (iii) a gated decoder that
fuses the two and takes the final decision at full resolution.

\subsection{Semantic Branch}
We read the token maps of four encoder blocks, $L_3, L_5, L_7, L_{11}$, the same levels as in the Feature2Pyramid neck of PANGAEA~\cite{pangaea}. The deepest level
carries the semantics of the scene: it is projected by a $1{\times}1$ convolution
with batch normalisation to $c_{\text{top}}=256$ channels, refined by a $3{\times}3$
convolution at token resolution for spatial context, and mapped to $c_8=128$
channels, which form the semantic input of the decoder at 1/8. The shallower
levels enter the decoder as skip connections, deeper levels at coarser stages:
$L_7$ at 1/4, $L_5$ at 1/2 and $L_3$ at 1/1. Each skip is projected to the width of
its stage by a $1{\times}1$ convolution at token resolution, and only then upsampled
bilinearly. As both operations are linear, their order does not change the result, while the $D$-channel maps are never materialised at
high resolution, which keeps the head light.

\subsection{Image Branch}
A thin CNN processes all $C$ bands at full resolution, including those that the
encoder does not receive, such as near- and short-wave infrared for RGB models. A
$3{\times}3$ convolution with batch normalisation and GELU produces 32 channels at
1/1; three depthwise-separable blocks with stride 2 then produce 64, 96 and 128
channels at 1/2, 1/4 and 1/8. A depthwise-separable block (DWSep) is a depthwise
$3{\times}3$ convolution followed by a pointwise $1{\times}1$ convolution, each
with batch normalisation and GELU. We denote by $d_k$ the output of this branch at
$1/k$. It plays the role of the contracting path of a U-Net, whose bottleneck is the 
encoder.

\subsection{Gated Fusion and Full-Resolution Decision}
The decoder has four stages $k\in\{8,4,2,1\}$ at $1/k$, with $c_k=128, 96, 64, 32$
channels, the same widths as the image branch at each scale. At each stage, a
semantic input $s\in\mathbb{R}^{c_k\times H/k\times W/k}$ and the image detail
$d=d_k$ are fused by a gate. At 1/8, $s$ is the upsampled output of the semantic
branch; at the later stages, it is the output of the previous stage, reduced to
$c_k$ channels by a $1{\times}1$ convolution and upsampled bilinearly by 2, plus
the corresponding skip connection. The gate computes
\begin{equation}
g=\sigma(W_g[s,d]),\quad z=s+g\odot W_d\,d,\quad \text{out}=\mathrm{DWSep}(z),
\label{eq:gate}
\end{equation}
where $[\cdot,\cdot]$ is channel concatenation, $W_g$ and $W_d$ are $1{\times}1$
convolutions to $c_k$ channels ($W_g$ with bias), $\sigma$ is the element-wise
logistic sigmoid, so that $g\in(0,1)^{c_k\times H/k\times W/k}$, and $\odot$ is
the element-wise product. In this way, the semantics decide, per pixel and per
channel, how much image detail to trust: the gate can let an edge through where the
class changes and suppress texture inside a homogeneous region. The output of the
1/1 stage is classified by a $1{\times}1$ convolution, so that $\hat{Y}$ is produced
directly at the input resolution. An upsampling still exists, but on features: the
final decision is a non-linear function, computed at full resolution, of both the
encoder semantics and the image. The head is trained with Eq.~\eqref{eq:objective}.


\section{Experiments}\label{sec:experiments}

Our experiments address three questions. First, we ask whether
\ours{} improves over feature-only and image-aware heads, in mIoU and especially
at boundaries (Section~\ref{sec:results}); second, which components drive the gains, and whether the resolution of the final decision matters (Section~\ref{sec:ablation}); and third, what the GFM
still contributes once the head sees the image (Section~\ref{sec:gfm}).
All experiments follow the benchmark protocol, with the encoder
kept frozen so that every head receives the same features
(Section~\ref{sec:setup}). The Appendix gives the details of the splits and
of the adaptation of the competing decoders, the results per GFM, the absolute
values of the ablations and qualitative examples on all seven datasets.

\begin{table}[t]
\centering
\footnotesize
\setlength{\tabcolsep}{2.2pt}
\resizebox{\columnwidth}{!}{%
\begin{tabular}{llcccc}
\toprule
Dataset & Sensor & GSD & $C\times H\times W$ & Cl. & Train/val/test \\
\midrule
DFC2020~\cite{dfc2020}             & S2  & 10\,m & $12\times256\times256$ & 8  & 5 folds, 986 total \\
Sen1Floods11~\cite{sen1floods11}   & S2  & 10\,m & $12\times512\times512$ & 2  & 252/89/89 \\
AI4SmallFarms~\cite{ai4smallfarms} & S2  & 10\,m & $4\times{\sim}510\times510$ & 2  & 42/8/10 tiles \\
HLS Burn Sc.~\cite{prithvi}        & HLS & 30\,m & $6\times512\times512$  & 2  & 486/54/264 \\
SA-crop-type~\cite{geobench}       & S2  & 10\,m & $12\times256\times256$ & 10 & 3000/1000/1000 \\
Cashew~\cite{geobench}             & S2  & 10\,m & $12\times256\times256$ & 7  & 5 folds, 1800 total \\
Cloud-S2~\cite{copernicusbench}     & S2 L1C & 10\,m & $13\times512\times512$ & 4  & 5 folds, 2817 total \\
\bottomrule
\end{tabular}}
\caption{Datasets. 
Cl. is the number of classes.
AI4SmallFarms comprises tiles of 496--807\,px per side (median $509\times511$).}
\label{tab:datasets}
\end{table}

\begin{table*}[t]
\centering
\setlength{\tabcolsep}{2.4pt}
\resizebox{\textwidth}{!}{%
\begin{tabular}{lcc cc cc cc cc cc cc cc ccc}
\toprule
& \multicolumn{2}{c}{Head cost} & \multicolumn{2}{c}{DFC2020} & \multicolumn{2}{c}{Sen1Floods11} &
\multicolumn{2}{c}{AI4SmallFarms} & \multicolumn{2}{c}{HLS Burn Scars} &
\multicolumn{2}{c}{SA-crop-type} & \multicolumn{2}{c}{Cashew} & \multicolumn{2}{c}{Cloud-S2} &
\multicolumn{3}{c}{Average} \\
\cmidrule(lr){2-3}\cmidrule(lr){4-5}\cmidrule(lr){6-7}\cmidrule(lr){8-9}\cmidrule(lr){10-11}\cmidrule(lr){12-13}%
\cmidrule(lr){14-15}\cmidrule(lr){16-17}\cmidrule(lr){18-20}
Head & Par.\,(M) & GFLOPs & mIoU & mBIoU & mIoU & mBIoU & mIoU & mBIoU & mIoU & mBIoU & mIoU & mBIoU & mIoU & mBIoU
& mIoU & mBIoU & mIoU & mBIoU & Rank \\
\midrule
\csname @@input\endcsname tables/main_results_cs2.tex
\bottomrule
\end{tabular}}
\caption{Comparison with feature-only heads, image-aware decoders and a U-Net trained from scratch. Test results (\%), mean over five frozen GFMs (CROMA, DOFA, RemoteCLIP, TerraMind, OlmoEarth) of the mean over five seeds; standard deviation over seeds of the GFM-averaged score is also reported. U-Net is trained from scratch. Head cost are computed at $256^2$ pixels, 12 bands, patch 16. Average: mean over the seven datasets and average rank over the 14 test columns among the nine heads. Best in bold, second underlined.}
\label{tab:main}
\end{table*}

\subsection{Experimental Settings}\label{sec:setup}

\paragraph{Datasets.}
We evaluate on seven public multispectral datasets (Table~\ref{tab:datasets}): land-cover
maps (DFC2020~\cite{dfc2020}), flood water (Sen1Floods11~\cite{sen1floods11}), smallholder
field boundaries (AI4SmallFarms~\cite{ai4smallfarms}), burn scars (HLS Burn Scars~\cite{prithvi}),
crop types and cashew plantations (SA-crop-type and Cashew, from GEO-Bench~\cite{geobench}) and
clouds and shadows (Cloud-S2~\cite{copernicusbench}, with the labels of CloudSEN12+~\cite{cloudsen12plus}).
Their label geometries range from wall-to-wall maps to binary masks and one-pixel
boundary lines (details in the Appendix).

\paragraph{Splits and preprocessing.}
We use the official splits wherever they are free of spatial leakage. The official splits of DFC2020, Cashew and
Cloud-S2 place test images next to, or at the same location as, training images; for these three datasets we build
five spatial folds, and seed $k$ uses fold $k$ for testing and fold $k{+}1$ for validation (details in
the Appendix). Inputs are standardised with statistics of the training split only.
Images larger than $256^2$ pixels are trained on random crops and evaluated with sliding windows of the same size and stride
128, averaging overlapping logits.

\paragraph{Geospatial foundation models.} We use five GFMs with ViT-B encoders and three
patch sizes: CROMA~\cite{croma} (patch 8, 12 S2 bands), DOFA~\cite{dofa} (patch 16,
wavelength-conditioned, all bands), RemoteCLIP~\cite{remoteclip} (patch 32, RGB),
TerraMind-1.0-base~\cite{terramind} (patch 16, S2 L1C modality) and
OlmoEarth-v1.3-base~\cite{olmoearth13} (patch 8). As is standard when comparing
GFMs~\cite{pangaea,geoevalharness}, every encoder is kept frozen and only the head is
trained, so that all heads receive the same features. Bands missing for an encoder are
set to the band mean after standardisation, as PANGAEA; bands that an encoder was not pre-trained on are not given to it. Images are processed at their native size, without resizing to the pre-training resolution, so that a token keeps its true ground footprint.

\paragraph{Compared methods.}
We compare \ours{} with three groups of methods, all trained under the same
protocol. \emph{Feature-only heads} decode from the frozen tokens alone and never
see the input image: a linear probe on the four levels concatenated, the all-MLP
head of SegFormer~\cite{segformer}, DPT~\cite{dpt}, and UPerNet with the
Feature2Pyramid neck of PANGAEA~\cite{pangaea}, the standard head for frozen GFMs.
\emph{Image-aware heads} pair the encoder features with an image branch. As no such head
has been proposed for frozen GFMs, we select three recent designs with official code: ViTMatte~\cite{vitmatte},
proposed for image matting with a fine-tuned plain ViT; Boxes2Pixels~\cite{boxes2pixels}, proposed for weakly
supervised defect segmentation, which fuses image detail at 1/4; and WEFT~\cite{weft}, proposed for remote sensing
object segmentation, which injects wavelet-expert image features at the token resolution and which we decode with
the pixel decoder of Mask2Former~\cite{mask2former}. All three originally update the encoder. We keep it frozen, give
each method the same multi-band image as \ours{}, and re-train all of them with our protocol, using their official
modules (details in the Appendix). Finally, we train a \emph{U-Net}~\cite{unet} from scratch on all bands, without any
foundation model, 
as a reference for whether a pre-trained
encoder is worth using at all.

\paragraph{Implementation details.} All heads share the same protocol: 10k
iterations, batch 8, AdamW (weight decay 0.01), 500 warm-up iterations and cosine
decay, random $90^\circ$ rotations and flips, cross-entropy loss (Dice for
AI4SmallFarms), and checkpoint selection on validation mIoU every 500 iterations.
The learning rate of each head is selected on DFC2020 validation (using DOFA) and
transferred unchanged to every dataset and encoder. We selected $2{\cdot}10^{-3}$ for \ours{}. Every configuration is run with five seeds. 

\paragraph{Evaluation metrics.} We report the mIoU and the mBIoU defined in Section~\ref{sec:oracle}, both in \%.

\begin{figure*}[t]
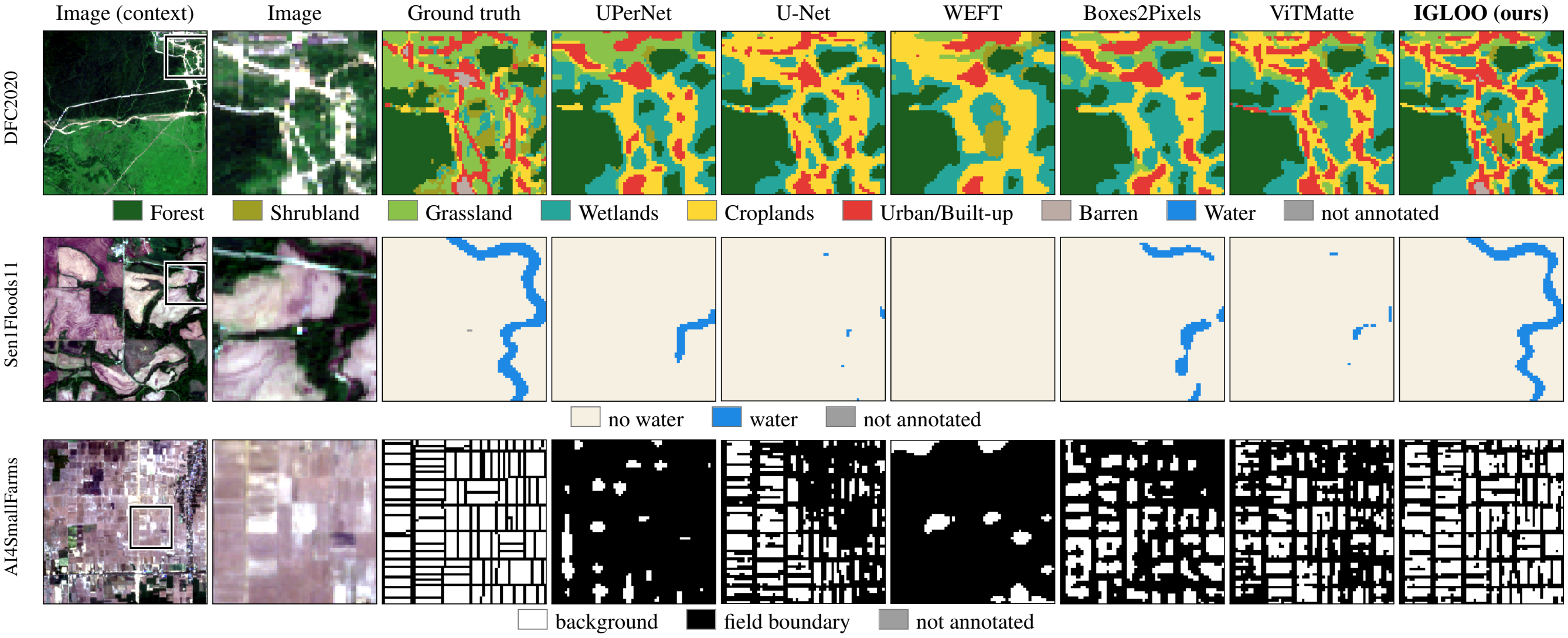

\centering
\begin{qualtable}
\qualheader{\textbf{\ours{} (ours)}}
\qualrow{dfc2020}{711}{DFC2020}
\multicolumn{10}{c}{\qualleg{dfc2020A}{Forest}\qualleg{dfc2020B}{Shrubland}\qualleg{dfc2020C}{Grassland}%
\qualleg{dfc2020D}{Wetlands}\qualleg{dfc2020E}{Croplands}\qualleg{dfc2020F}{Urban/Built-up}%
\qualleg{dfc2020G}{Barren}\qualleg{dfc2020H}{Water}\qualignore}\\\noalign{\vskip 4pt}
\qualrow{sen1floods11c256}{428_96_256}{Sen1Floods11}
\multicolumn{10}{c}{\qualleg{sen1floods11c256A}{no water}\qualleg{sen1floods11c256B}{water}\qualignore}\\\noalign{\vskip 4pt}
\qualrow{ai4smallfarms}{58_cambodia_512_352}{AI4SmallFarms}
\multicolumn{10}{c}{\qualleg{ai4smallfarmsA}{background}\qualleg{ai4smallfarmsB}{field boundary}\qualignore}\\
\end{qualtable}
\caption{Qualitative comparison on test examples with OlmoEarth (the best across these three datasets). First column shows a $256\times256$ patch of the selected zone with the $64\times64$ window enlarged in the other columns.}
\label{fig:qualitative}
\end{figure*}

\newif\ifablbars \ablbarsfalse
\ifablbars
\begin{figure*}[t]
\centering
\includegraphics[width=\textwidth]{figures/ablation_bars_nomados_cs2.pdf}
\caption{Ablations of \ours{}: difference from \ours{} (variant $-$ \ours{}, points of \%), test, mean over the five
GFMs $\times$ 5 seeds; absolute values in the Appendix and, for \ours{}, in
Table~\ref{tab:main}. Average: mean over the seven datasets. Head parameters in brackets. Fusion to 1/4 (1/2): the
decoder stops at that stage with GFM levels 7, 11 (5, 7, 11), and the logits are bilinearly upsampled. Last level
only: GFM block 11 alone. $^\dagger$Image branch and decoder alone, without GFM (5 seeds), compared with the
five-GFM mean of \ours{}.}
\label{fig:ablation}
\end{figure*}
\else
\begin{figure}[t]
\centering
\input{figures/ablation_heatmap_nomados_cs2_nogate.tex}
\caption{Ablation study of \ours{}: test mIoU and mBIoU of each variant minus
those of \ours{}, in percentage points, mean over five GFMs and five seeds.
Average: mean over the seven datasets.}
\label{fig:ablation}
\end{figure}
\fi

\subsection{Comparison with Competing Heads}\label{sec:results}
Table~\ref{tab:main} reports the test mIoU and mBIoU of every head, averaged over
the five 
GFMs for readability, each GFM being itself averaged over five
seeds; the U-Net uses no GFM and is averaged over seeds only. Results for every GFM
are reported in the Appendix. When we compare two heads, we also compare their
seed-averaged scores GFM by GFM, over the 35 (dataset, GFM) pairs; the U-Net, trained
on the same seeds and splits, is compared with \ours{} on each GFM. 

\paragraph{Comparison with feature-only heads.} With the same frozen features,
\ours{} improves the mBIoU of UPerNet by 9 to 22 points on four of the seven datasets, and by about 3 points on SA-crop-type, Cashew and Cloud-S2, where
boundaries remain hard for every head. It also improves the mIoU on all seven
datasets, by 1.0 to 15.0 points, while being 34$\times$ smaller and requiring about
40$\times$ fewer FLOPs. GFM by GFM, \ours{} obtains a higher mBIoU than UPerNet in all 35 pairs and a higher mIoU in 34.
Neither the lighter heads nor DPT, which decodes up to 1/2 from the tokens alone, close this gap. The contrast is starkest on AI4SmallFarms, where the target is itself a one-pixel boundary: on average, every
feature-only head stays below 34\% mIoU, whereas the heads that see the image exceed 44\%, except WEFT (33.9\%), whose image features are injected at the
token resolution.

\paragraph{Comparison with image-aware decoders.} Two of the three image-aware
competitors, ViTMatte and Boxes2Pixels, outperform UPerNet at boundaries on every
dataset on average, and in 28 and 30 of the 35 pairs, with a fraction of its
parameters. WEFT, whose image features are injected at token resolution, does not:
its mBIoU exceeds that of UPerNet in only 8 of the 35 pairs, and its higher average
on Sen1Floods11 and HLS Burn Scars comes from RemoteCLIP, with which UPerNet fails;
with the other four GFMs, it is below UPerNet in three of the four pairs on both
datasets. The strongest competitor, ViTMatte, is on par with \ours{} in mIoU on
Sen1Floods11 and below it on the other six datasets, by 1.0 to 2.0 points; \ours{}
also obtains a higher mBIoU on all seven datasets, and with every GFM, with
2.6$\times$ fewer parameters and 5.5$\times$ fewer FLOPs. Boxes2Pixels, which fuses
image detail only at 1/4, is below \ours{} in mBIoU on every dataset and in 34 of the
35 pairs, although it matches \ours{} in mIoU on Cashew and Cloud-S2. 
Overall, \ours{} has the best average rank among all nine models (1.4), ahead of Boxes2Pixels (2.9), ViTMatte and the U-Net (3.2 each), and the best mean mIoU and mBIoU (62.5\% and 31.5\%). These results indicate that image guidance matters more than decoder capacity, provided that the image reaches the final decision.

\paragraph{Comparison with a U-Net trained from scratch.} The U-Net remains a strong
reference. It is on par with \ours{} on AI4SmallFarms, and matches its mIoU on HLS
Burn Scars with a higher mBIoU ($+1.9$ on average, and with every GFM), in line with
Cryo-Bench~\cite{cryobench}. On the other datasets it is below \ours{} with every
GFM, most clearly on SA-crop-type (34.6 vs.\ 38.3 mIoU), the dataset with the most
classes, where the semantics of the frozen GFM matter most. \ours{} thus combines
the semantics of the GFM with most of the boundary quality of the U-Net, with 3\% of
its parameters and 2\% of its FLOPs.

\paragraph{Qualitative analysis.} Figure~\ref{fig:qualitative} enlarges one example
for three of the seven datasets (more qualitative results are in the Appendix). UPerNet and WEFT produce blobs that follow the
token grid. UPerNet keeps only a fragment of the narrow river on Sen1Floods11 and
WEFT misses it entirely, and on AI4SmallFarms both mark almost the whole window as boundary. The heads
that decode up to full resolution recover thinner structures, but the river is
broken or lost by U-Net, Boxes2Pixels and ViTMatte, and their field boundaries are
fragmented; \ours{} keeps the river continuous and draws most boundaries as
connected lines.

\subsection{Ablation Study}\label{sec:ablation}
To verify the contribution of each component, we train variants of \ours{} under the same protocol and compare them with it on the same combinations of dataset, GFM and seed, and summarise the results in Figure~\ref{fig:ablation}.

\paragraph{Effect of the image branch.} The image branch makes the largest
difference. Without it, the decoder still reaches full resolution but can only
refine the semantic path, and the mBIoU drops by 14.5 points on average. 
The decoder cannot invent geometry that the tokens do not contain.

\paragraph{Effect of the spectral bands.} Feeding the image branch with RGB only
lowers the mBIoU by 4.2 points on average and in 31 of the 35 (dataset, GFM) pairs,
most on Sen1Floods11 ($-16.7$) and HLS Burn Scars ($-6.5$), where water and burned
areas are best separated in the infrared; the few exceptions, on SA-crop-type and
Cloud-S2, stay within 0.3 points. RemoteCLIP, the only encoder restricted to RGB,
loses most ($-8.1$ mBIoU), and its gap to the best GFM grows from 1.0 to 6.7 points;
the other GFMs, which receive the multispectral bands only at token resolution, also
lose 2.4 to 4.3 points (per-GFM results in the Appendix). Even with RGB only,
the head exceeds UPerNet in mBIoU in 34 of the 35 pairs (27.3 vs.\ 21.2 on average),
keeping about 60\% of the gain of \ours{}: the decision resolution and the extra
bands contribute separately.

\paragraph{Effect of the decision resolution.} Stopping the fusion at 1/4 or 1/2 and
upsampling the logits, as heads that decode to these resolutions do, costs 5.0 and
1.3 mBIoU on average
, and on every
dataset the loss grows with the upsampling factor. This is the direct test of our
claim that the decision should be taken at full resolution, and the loss is largest
on thin structures, about 12 mBIoU at 1/4 on Sen1Floods11 and AI4SmallFarms. It is
smallest on Cloud-S2, where stopping at 1/2 costs only 0.1 point: there, the oracle
at 1/2 still reaches 88.0\% mBIoU, far above every head (at most 21.2\%), so the
errors come from recognising the classes, e.g., where a thin cloud ends, rather than
from the decision resolution. The comparison with the oracle of Section~\ref{sec:oracle}
points the same way: on Sen1Floods11, the heads that decide at 1/4, UPerNet and
Boxes2Pixels, stay below the mBIoU of the oracle at 1/4 (48.0\%), whereas the U-Net,
ViTMatte and \ours{}, which decide at full resolution, exceed it.

\paragraph{Effect of the gate.} Replacing the semantic gate with a plain sum
($z=s+W_d\,d$ in Eq.~\eqref{eq:gate}) changes the mIoU very little (0.1 point on
average), but it lowers the mBIoU on six of the seven datasets, by 0.2 points on
average and by up to 0.7 on Sen1Floods11, whose thin water channels are the
hardest boundaries. The gate therefore gives a small but consistent help in
placing the boundaries, at a cost of 0.06\,M parameters, and we keep it in
\ours{}.

\paragraph{Effect of the intermediate GFM levels.} Using only the last GFM level
costs little, 0.4 mIoU and 0.3 mBIoU on average and at most 0.7 mIoU, on DFC2020 and
SA-crop-type, which have the most classes. The intermediate levels add
some semantics, while the geometry comes from the image branch.

\subsection{Role of the Foundation Model}\label{sec:gfm}
With \ours{}, the five GFMs reach nearly identical scores, which raises the question
of whether the encoder matters at all once the head sees the image.

\paragraph{Sensitivity to the encoder.} Figure~\ref{fig:scatter} shows every head on
every GFM. With feature-only heads, the choice of GFM changes the average mIoU by 7
to 9 points and the mBIoU by about 12, with RemoteCLIP always
last. 
Image-aware heads narrow this spread considerably, and most when the image reaches the final decision: with Boxes2Pixels, which decides at 1/4, the GFMs still differ by 1.5 mIoU and 2.2 mBIoU points, whereas with ViTMatte and \ours{}, which decide at full resolution, they differ by at most 1.5 and 1.2 mIoU and 1.0 mBIoU points, and RemoteCLIP is no longer the weakest encoder in mIoU. Since the image supplies the geometry, the head no longer depends on the encoder's token footprint.

\paragraph{Removing the encoder.} Without the encoder, the image branch and decoder form a 0.17\,M-parameter network. On the binary
tasks, it stays within one mIoU point of \ours{} and close to the U-Net trained from
scratch.
The GFM matters when the classes are
semantic: $+2.8$ mIoU on Cashew (7 classes), $+3.6$ on DFC2020 (8), $+3.7$ on
Cloud-S2 (4), and $+6.3$ on SA-crop-type (10). On average it adds 2.6 mIoU. 
Boundaries, instead, come mostly from the image: without the GFM, the mBIoU drops
by at most 3.2 points. Hence, the image branch supplies the geometry, which no
longer depends on the token footprint or on the bands each encoder receives, while
the GFM supplies the semantics. This also suggests that much of the gap between
encoders observed with feature-only heads stems from their resolution and input
bands rather than from the quality of their representations.

\section{Conclusion}

We presented \ours{}, a lightweight segmentation head for GFMs that takes
semantics from the encoder and geometry from the image, and classifies every
pixel at the input resolution. An oracle analysis shows that,
even with perfect semantics, deciding at the resolution of standard heads
misplaces many boundaries, and our ablations confirm that the decision
resolution, more than decoder capacity, drives boundary quality. Across seven
datasets, five GFMs and five seeds, \ours{} substantially improves the
boundaries of standard heads and matches or exceeds recent image-aware decoders
at a fraction of their cost. More broadly, our results suggest that evaluating
frozen GFMs with feature-only heads partly reflects their token footprint and
input bands rather than their representations, a confound that image guidance
helps remove. All our datasets are at 10--30\,m and a U-Net trained from
scratch remains competitive on two binary tasks; extending \ours{} to
very-high-resolution imagery is left to future work.

\paragraph{Use of AI.}
The authors used Claude (Anthropic) to assist with code development, experiment
management, generating tables and figures, and polishing their drafts. All ideas,
design choices and claims are their own; they checked all results and text and
take full responsibility.

\bibliographystyle{named}
\bibliography{references}

\clearpage
\appendix
\section*{Appendix}
\setcounter{table}{0}\setcounter{figure}{0}
\renewcommand{\thetable}{A\arabic{table}}
\renewcommand{\thefigure}{A\arabic{figure}}

\section{Datasets, Splits and Preprocessing}\label{sec:splits}
\paragraph{Datasets.}
The seven datasets cover land cover, water, agriculture, fire monitoring and cloud screening, with
very different label geometries: wall-to-wall maps, binary masks and one-pixel
boundary lines. Six are acquired by Sentinel-2 at 10\,m and one by HLS at 30\,m.
\emph{DFC2020}~\cite{dfc2020} provides semi-manually refined land-cover maps with
eight classes over globally distributed scenes. \emph{Sen1Floods11}~\cite{sen1floods11}
provides hand-labelled water masks from flood events on several continents.
\emph{AI4SmallFarms}~\cite{ai4smallfarms} targets the delineation of smallholder
fields in Vietnam and Cambodia, where the label is the one-pixel boundary line
between fields. \emph{HLS Burn Scars}~\cite{prithvi} provides burn-scar masks on
Harmonized Landsat Sentinel-2 imagery. From GEO-Bench~\cite{geobench} we use
\emph{SA-crop-type}, with ten crop types over agricultural fields in South Africa,
and \emph{Cashew}, with cashew plantations in Benin observed at 72 locations and 25
dates. Finally, \emph{Cloud-S2}, from Copernicus-Bench~\cite{copernicusbench},
provides the expert labels of CloudSEN12+~\cite{cloudsen12plus} (clear, thick cloud,
thin cloud and cloud shadow) on Sentinel-2 top-of-atmosphere images from 1{,}498
locations worldwide, several of them observed at more than one date.

\paragraph{Splits.}
We use the official splits wherever they are free of spatial leakage. On HLS Burn Scars, the official validation folder is the test set and the training folder is split as in PANGAEA~\cite{pangaea};  three datasets require new splits. DFC2020 patches are tiles of contiguous scenes, so a random split puts most test patches next to a training patch; the official split of Cashew tests on two locations whose windows overlap training windows (88\% of their rows and columns, median); and the official split of Cloud-S2 tests 56\% of its images on a location that is also in the training set, at another date. For all three, we build five spatial folds: over mosaic blocks balanced on the class distribution with a one-cell buffer for DFC2020; over whole locations for Cashew, where any location that shares pixels with a validation or test one is dropped from training; and over whole locations, balanced on the number of images and on the class distribution, for Cloud-S2, whose locations never overlap. Seed $k$ uses fold $k$ for testing and fold $k{+}1$ for validation. All Sentinel-2 datasets use every band except the cirrus band B10, which we keep on Cloud-S2, where it is informative for thin clouds. Inputs are standardised with statistics of the training split only.
Images larger than the crop size are trained on random $256^2$ crops and evaluated with sliding windows of the same size and stride 128, averaging overlapping logits.

\section{Adaptation of the Image-Aware Decoders}\label{sec:competitors}
In their original form, ViTMatte, Boxes2Pixels and WEFT update the encoder weights; for a fair comparison, we keep
the encoder frozen, as for every other head, give each method the same multi-band image as \ours{}, and train it
with the protocol of the main paper (same schedule, loss and checkpoint selection; learning rate selected on DFC2020
validation as for every head):
\begin{itemize}
\item \textbf{ViTMatte}~\cite{vitmatte}, proposed for image matting with a
fine-tuned plain ViT. We use the official detail-capture module, with a softmax
classifier instead of the alpha matte and one fusion block per factor of 2
between the token grid and the input ($\log_2 p$ blocks).
\item \textbf{Boxes2Pixels}~\cite{boxes2pixels}, proposed for weakly supervised
defect segmentation with a partially tuned DINOv2. We use the official decoder
(layers 1, 2, 4 and 7, PixelShuffle decoder, detail branch fused at 1/4, bilinear
upsampling to 1/1; verified against the official code), and drop BitFit and the
components specific to weak supervision (pseudo-labels, self-correction, EMA).
\item \textbf{WEFT}~\cite{weft}, proposed for remote sensing object
segmentation, where wavelet experts guide the fine-tuning of a large encoder. We
keep its wavelet-expert image branch and deformable-attention injector, but apply
them after the frozen encoder, to its four levels, instead of injecting them into
trainable encoder blocks, and decode the resulting pyramid with the multi-scale
deformable-attention pixel decoder of Mask2Former~\cite{mask2former}, configured as in WEFT.
Since the Mask2Former transformer decoder requires its own matching loss and longer
schedules, we replace it with a per-pixel classifier on the pixel-decoder output at
1/4 of the input resolution, bilinearly upsampled, so that WEFT is trained with the
same loss as every other head.
\end{itemize}

\section{Results per Foundation Model}\label{sec:perfm}

Table~\ref{tab:perfm} reports, for every frozen GFM, the test results that are averaged over the five GFMs in
Table~\ref{tab:main}. Same runs, splits and protocol as in the main paper.

\begin{table*}[p]
\centering
\scriptsize
\setlength{\tabcolsep}{3pt}
\resizebox{\textwidth}{!}{%
\begin{tabular}{l cc cc cc cc cc cc cc}
\toprule
& \multicolumn{2}{c}{DFC2020} & \multicolumn{2}{c}{Sen1Floods11} & \multicolumn{2}{c}{AI4SmallFarms} &
\multicolumn{2}{c}{HLS Burn Scars} & \multicolumn{2}{c}{SA-crop-type} & \multicolumn{2}{c}{Cashew} &
\multicolumn{2}{c}{Cloud-S2} \\
\cmidrule(lr){2-3}\cmidrule(lr){4-5}\cmidrule(lr){6-7}\cmidrule(lr){8-9}\cmidrule(lr){10-11}\cmidrule(lr){12-13}%
\cmidrule(lr){14-15}
Head & mIoU & mBIoU & mIoU & mBIoU & mIoU & mBIoU & mIoU & mBIoU & mIoU & mBIoU & mIoU & mBIoU & mIoU & mBIoU \\
\csname @@input\endcsname tables/perfm_results_cs2.tex
\bottomrule
\end{tabular}}
\caption{Test results (\%) per frozen GFM, mean over five seeds with the standard deviation. Best value per GFM and column in bold (U-Net excluded). $\dagger$: image-aware decoders adapted to a frozen encoder.
}
\label{tab:perfm}
\end{table*}

\section{Resolution Oracle}\label{app:oracle}

Table~\ref{tab:oracle} gives the values plotted in Figure~\ref{fig:oracle}: test mIoU and mBIoU of an oracle that
knows the reference labels but decides at 1/$f$ of the input resolution. Its class scores at 1/$f$ are the
average-pooled one-hot labels (the class fractions in each $f\times f$ block; non-annotated pixels count for no
class), bilinearly upsampled to the input size and arg-maxed. Test images, labels, metric and boundary width
($d=3$\,px) are those of Table~\ref{tab:main}. 
The oracle uses no model, so it depends only on the dataset and on $f$.
It is a reference rather than a strict bound: where a class is thinner than the block (the one-pixel boundaries of
AI4SmallFarms), the block average never favours it, while a trained head can.

\begin{table*}[p]
\centering
\small
\csname @@input\endcsname tables/oracle_nomados_cs2.tex
\caption{Resolution oracle, test (\%), mIoU and mBIoU at decision resolution 1/$f$ (Figure~\ref{fig:oracle}).
Average: mean over the seven datasets.}
\label{tab:oracle}
\end{table*}

\section{Spectral Bands of the Image Branch, per GFM}\label{sec:rgb-perfm}

Table~\ref{tab:rgb-perfm} breaks down the ``RGB image branch'' ablation of Figure~\ref{fig:ablation} by GFM: the
image branch receives only the RGB bands, while the encoder still receives its usual bands. Only
RemoteCLIP is an RGB encoder; the other four GFMs receive all bands of each dataset (except B10 on Cloud-S2 for
CROMA and OlmoEarth). With the full image branch, the five GFMs are within 1.2 mIoU and 1.0 mBIoU of each other on
average. With the RGB branch, RemoteCLIP loses 4.6 mIoU and 8.1 mBIoU on average, about twice as much as any other
GFM in mBIoU (2.4 to 4.3). The loss is largest where the
classes are defined spectrally, i.e., water on Sen1Floods11 ($-32.6$ mBIoU, against $-10.1$ to $-15.3$ for the
other GFMs) and burn scars on HLS Burn Scars ($-12.0$, against $-3.4$ to $-7.5$). The bands that RemoteCLIP never
saw during pre-training thus reach the decision only through the image branch. The other GFMs lose less, but still
lose: they see the same bands only at the token resolution. On Cloud-S2, where clouds are already bright in the
visible bands, the RGB branch changes the mBIoU of the multispectral GFMs by at most 0.4 point, but still costs
RemoteCLIP 1.0.

\begin{table*}[p] 
\centering
\scriptsize
\setlength{\tabcolsep}{3pt}
\resizebox{\textwidth}{!}{%
\begin{tabular}{l cc cc cc cc cc cc cc cc}
\toprule
& \multicolumn{2}{c}{DFC2020} & \multicolumn{2}{c}{Sen1Floods11} & \multicolumn{2}{c}{AI4SmallFarms} &
\multicolumn{2}{c}{HLS Burn Scars} & \multicolumn{2}{c}{SA-crop-type} & \multicolumn{2}{c}{Cashew} &
\multicolumn{2}{c}{Cloud-S2} & \multicolumn{2}{c}{Average} \\
\cmidrule(lr){2-3}\cmidrule(lr){4-5}\cmidrule(lr){6-7}\cmidrule(lr){8-9}\cmidrule(lr){10-11}\cmidrule(lr){12-13}%
\cmidrule(lr){14-15}\cmidrule(lr){16-17}
Image branch & mIoU & mBIoU & mIoU & mBIoU & mIoU & mBIoU & mIoU & mBIoU & mIoU & mBIoU & mIoU & mBIoU & mIoU & mBIoU & mIoU & mBIoU \\
\csname @@input\endcsname tables/abl_rgb_perfm_cs2.tex
\bottomrule
\end{tabular}}
\caption{Image branch with all bands (\ours{}) or with RGB only, per frozen GFM, test (\%), mean over five seeds.
$\Delta$: RGB $-$ \ours{}. Average: mean over the seven datasets.}
\label{tab:rgb-perfm}
\end{table*}

\section{Qualitative Examples}\label{sec:qual}

Figures~\ref{fig:qual-dfc2020}--\ref{fig:qual-cloud_s2} show further test examples, with the same heads and
colour conventions as Figure~\ref{fig:qualitative}. For each dataset a single GFM is used for every head: the one
with the highest test mIoU averaged over the five GFM-based heads (OlmoEarth on DFC2020, Sen1Floods11 and AI4SmallFarms,
CROMA on HLS Burn Scars, SA-crop-type and Cashew, TerraMind on Cloud-S2). Every figure enlarges
a $64\times64$ window of each $256\times256$ example.

\qualidsfalse 
\renewcommand{\qualscale}{0.9} 
\csname @@input\endcsname figures/qual_tables_preprint.tex

\end{document}

%% file: figures/qual_macros.tex
\input{figures/qual_panels/legend_colors.tex}
\newlength{\qualsep}
\newlength{\qualframe}
\newlength{\quallabw}
\newlength{\qualw}
\newif\ifqualids\qualidstrue 

\newcommand{\qualfirst}[1]{#1&}
\newcommand{\qualncol}{10}
\providecommand{\qualscale}{1}
\newcommand{\qualsetw}{\setlength{\qualw}{\dimexpr(\linewidth-\quallabw-9\qualsep-18\qualframe)/9\relax}%
  \setlength{\qualw}{\qualscale\qualw}}
\newcommand{\qp}[1]{\raisebox{-.5\height}{{\setlength{\fboxsep}{0pt}\setlength{\fboxrule}{\qualframe}%
  \fbox{\includegraphics[width=\qualw]{figures/qual_panels/#1.png}}}}}
\newcommand{\qh}[1]{\makebox[\qualw]{\scriptsize\strut #1}}
\newcommand{\qlab}[1]{\makebox[\quallabw]{\rotatebox[origin=c]{90}{\tiny\renewcommand{\arraystretch}{0.9}\begin{tabular}{@{}c@{}}#1\end{tabular}}}}
\newcommand{\qualrow}[3]{\qualfirst{\qlab{#3}}\qp{#1/#2_context}&\qp{#1/#2_image}&\qp{#1/#2_gt}&\qp{#1/#2_upernet}%
  &\qp{#1/#2_unet}&\qp{#1/#2_weft}&\qp{#1/#2_b2p}&\qp{#1/#2_vitmatte}&\qp{#1/#2_igloo}\\\noalign{\vskip\qualsep}}
\newcommand{\qualheader}[1]{\qualfirst{}\qh{Image (context)}&\qh{Image}&\qh{Ground truth}&\qh{UPerNet}&\qh{U-Net}&\qh{WEFT}%
  &\qh{Boxes2Pixels}&\qh{ViTMatte}&\qh{#1}\\\noalign{\vskip 1pt}}
\newenvironment{qualtable}{\ifqualids\else\setlength{\quallabw}{-\qualsep}\renewcommand{\qualfirst}[1]{}%
  \renewcommand{\qualncol}{9}\fi 
  \qualsetw\setlength{\tabcolsep}{0.5\qualsep}\renewcommand{\arraystretch}{0}%
  \begin{tabular}{@{}*{\qualncol}{c}@{}}}{\end{tabular}}
\newcommand{\qualleg}[2]{\mbox{{\setlength{\fboxsep}{0pt}\setlength{\fboxrule}{0.3pt}%
  \fcolorbox{black!55}{#1}{\rule{0pt}{0.6em}\rule{0.9em}{0pt}}}~\scriptsize #2}\hspace{0.9em plus 0.3em}}
\newcommand{\qualignore}{\qualleg{qualignore}{not annotated}}

%% file: figures/qual_panels/legend_colors.tex
\definecolor{dfc2020A}{rgb}{0.1059,0.3686,0.1255}
\definecolor{dfc2020B}{rgb}{0.6196,0.6157,0.1412}
\definecolor{dfc2020C}{rgb}{0.5451,0.7647,0.2902}
\definecolor{dfc2020D}{rgb}{0.1490,0.6510,0.6039}
\definecolor{dfc2020E}{rgb}{0.9922,0.8471,0.2078}
\definecolor{dfc2020F}{rgb}{0.8980,0.2235,0.2078}
\definecolor{dfc2020G}{rgb}{0.7373,0.6667,0.6431}
\definecolor{dfc2020H}{rgb}{0.1176,0.5333,0.8980}
\definecolor{sen1floods11c256A}{rgb}{0.9608,0.9412,0.8824}
\definecolor{sen1floods11c256B}{rgb}{0.1176,0.5333,0.8980}
\definecolor{ai4smallfarmsA}{rgb}{1.0000,1.0000,1.0000}
\definecolor{ai4smallfarmsB}{rgb}{0.0000,0.0000,0.0000}
\definecolor{hlsburnscarsA}{rgb}{0.9373,0.9020,0.8235}
\definecolor{hlsburnscarsB}{rgb}{0.7176,0.1098,0.1098}
\definecolor{sacroptypeA}{rgb}{0.1216,0.4667,0.7059}
\definecolor{sacroptypeB}{rgb}{1.0000,0.4980,0.0549}
\definecolor{sacroptypeC}{rgb}{0.1725,0.6275,0.1725}
\definecolor{sacroptypeD}{rgb}{0.8392,0.1529,0.1569}
\definecolor{sacroptypeE}{rgb}{0.5804,0.4039,0.7412}
\definecolor{sacroptypeF}{rgb}{0.5490,0.3373,0.2941}
\definecolor{sacroptypeG}{rgb}{0.8902,0.4667,0.7608}
\definecolor{sacroptypeH}{rgb}{0.0000,0.0000,0.0000}
\definecolor{sacroptypeI}{rgb}{0.7373,0.7412,0.1333}
\definecolor{sacroptypeJ}{rgb}{0.0902,0.7451,0.8118}
\definecolor{cashewspA}{rgb}{0.4000,0.7608,0.6471}
\definecolor{cashewspB}{rgb}{0.9882,0.5529,0.3843}
\definecolor{cashewspC}{rgb}{0.5529,0.6275,0.7961}
\definecolor{cashewspD}{rgb}{0.9059,0.5412,0.7647}
\definecolor{cashewspE}{rgb}{0.6510,0.8471,0.3294}
\definecolor{cashewspF}{rgb}{1.0000,0.8510,0.1843}
\definecolor{cashewspG}{rgb}{0.8980,0.7686,0.5804}
\definecolor{cloud_s2A}{rgb}{0.2314,0.4902,0.2314}
\definecolor{cloud_s2B}{rgb}{1.0000,1.0000,1.0000}
\definecolor{cloud_s2C}{rgb}{0.6196,0.7922,0.8824}
\definecolor{cloud_s2D}{rgb}{0.2588,0.2588,0.2588}
\definecolor{qualignore}{rgb}{0.6196,0.6196,0.6196}

%% file: figures/method_sep.tex
\begin{tikzpicture}[
  font=\scriptsize, >={Stealth[length=1.6mm]},
  box/.style={draw, rounded corners=1pt, minimum height=4.6mm, inner sep=1.5pt, align=center},
  lt/.style={box, fill=orange!22}, gt/.style={box, fill=green!18, minimum width=11mm},
  pj/.style={box, fill=blue!8, minimum width=7mm}]
  \def\R{3.6}\def\H{5.6}
  \fill[blue!4] (-5.2,-0.75) rectangle (5.4,0);
  \draw[blue!40!gray, thick] (-5.2,0) -- (5.4,0);
  \fill[cyan!6] (-\R,0) arc[start angle=180, end angle=0, x radius=\R, y radius=\H] -- cycle;
  \begin{scope}
    \clip (-\R,0) arc[start angle=180, end angle=0, x radius=\R, y radius=\H] -- cycle;
    \foreach \y in {0.8,1.8,2.8,3.8,4.8} \draw[cyan!40!gray!45] (-\R,\y) -- (\R,\y);
    \foreach \r/\o/\y in {0/0/0,1/0.6/0.8,2/0/1.8,3/0.6/2.8,4/0/3.8,5/0.6/4.8}{
      \foreach \x in {-4.2,-3.0,...,4.2} \draw[cyan!40!gray!45] (\x+\o,\y) -- (\x+\o,\y+1.0);}
  \end{scope}
  \draw[blue!50!gray, thick] (-\R,0) arc[start angle=180, end angle=0, x radius=\R, y radius=\H];
  \node[font=\scriptsize\bfseries, blue!40!black] at (0,5.0) {\ours{} head};
  \fill[gray!55] (-1.12,0) arc[start angle=180, end angle=0, x radius=1.12, y radius=0.8] -- cycle;
  \draw[blue!50!gray, thick] (-1.12,0) arc[start angle=180, end angle=0, x radius=1.12, y radius=0.8];
  \node[box, fill=gray!12, font=\tiny] (cls) at (0,0.3) {$1{\times}1$ classifier};
  \node[align=center, font=\tiny] (out) at (0,-0.5) {logits $K{\times}H{\times}W$ (no interpolation)};
  \draw[->] (cls) -- (out);
  \node[draw=blue!50!gray, thick, rounded corners=2pt, fill=blue!16, minimum width=25mm, minimum height=9.5mm]
    (gfm) at (3.55,5.85) {};
  \node[align=left, font=\scriptsize, anchor=west] at ($(gfm.west)+(0.62,0)$)
    {GFM encoder
    };
  \begin{scope}[shift={($(gfm.west)+(0.33,0)$)}, blue!60!black, line width=0.45pt, line cap=round]
    \foreach \a in {90,150,...,450}{
      \draw (0,0) -- (\a:0.2);
      \draw ($(\a:0.12)$) -- ++(\a+40:0.065);
      \draw ($(\a:0.12)$) -- ++(\a-40:0.065);}
  \end{scope}
  \foreach \i/\s/\y/\x/\c/\l in {1/{1/1}/1.3/2.75/32/L_{3}, 2/{1/2}/2.3/2.55/64/L_{5},
                                 4/{1/4}/3.3/2.15/96/L_{7}, 8/{1/8}/4.3/1.70/128/L_{11}}{
    \node[lt] (d\i) at (-\x,\y) {conv\\[-2pt]\s};
    \node[gt] (g\i) at (0,\y) {Gate \s\\[-2pt]{\tiny\c}};
    \node[pj] (p\i) at (\x,\y) {$1{\times}1$\\[-2pt]$\uparrow$};
    \draw[->] (d\i) -- (g\i);
    \draw[->] (p\i) -- (g\i);
    \draw[->, blue!60!black] (4.6,\y) -- node[above, font=\tiny, pos=0.42, inner sep=1pt]{$\l$} (p\i.east);}
  \foreach \a/\b in {1/2,2/4,4/8}{\draw[->] (d\a) -- node[left, font=\tiny, inner sep=1pt]{$\downarrow\!2$} (d\b);}
  \foreach \a/\b in {8/4,4/2,2/1}{\draw[->] (g\a) -- node[right, font=\tiny, inner sep=1pt]{$\uparrow\!2$} (g\b);}
  \draw[->] (g1) -- (cls);
  \draw[blue!60!black, thick] (4.6,0|-gfm.south) -- (4.6,1.3);
  \node[font=\tiny, blue!60!black, rotate=-90, anchor=south] at (4.68,2.8) {tokens};
  \node[inner sep=0pt, draw=gray!70, line width=0.3pt] (img) at (-4.55,1.3)
    {\includegraphics[width=8.5mm]{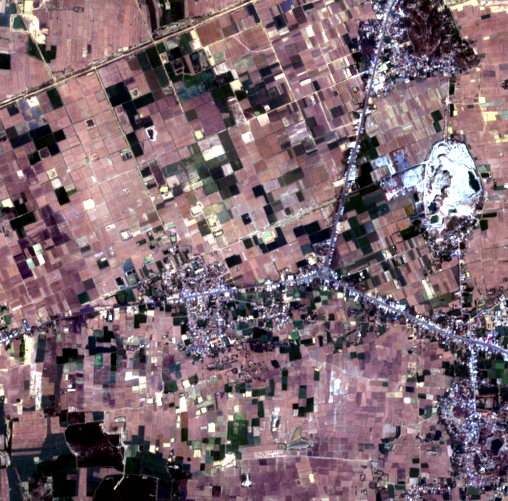}};
  \node[font=\tiny, below=0.5mm of img] {$C{\times}H{\times}W$};
  \draw[->] (img.east) -- (d1.west);
  \draw[->] (img.north) |- (gfm.west);
  \node[draw, dashed, rounded corners, align=left, font=\tiny, fill=white, anchor=north] at (0.1,-0.85)
    {Gate$(s,d)$: $g=\sigma(W_g[s,d])$,\; $z=s+g\odot W_d\,d$,\; out $=\mathrm{DWSep}(z)$\quad
     $s$: semantic path,\; $d$: image detail};
\end{tikzpicture}

%% file: figures/ablation_heatmap_nomados_cs2_nogate.tex
\def\abllabw{20mm}      
\def\ablcellh{3.9mm}    
\def\ablavgsep{0.6mm}   
\def\ablpanelsep{4.2mm} 
\def\ablfont{\fontsize{5.6}{6.5}\selectfont}  
\def\abllabfont{\fontsize{6.3}{7.5}\selectfont} 
\def\ablangle{35}      
\begingroup\setlength{\unitlength}{1pt}%
\pgfmathsetlengthmacro{\ablcellw}{(\columnwidth-\abllabw-\ablavgsep)/8}%
\newcommand{\ablcell}[6]{%
  \pgfmathsetlengthmacro{\ablx}{\abllabw+#1*\ablcellw+(#1>6)*\ablavgsep}%
  \pgfmathsetlengthmacro{\ablcy}{-(#2+#3*7)*\ablcellh-#3*\ablpanelsep}%
  \definecolor{ablfill}{HTML}{#5}%
  \fill[ablfill] (\ablx,\ablcy) rectangle ++(\ablcellw,-\ablcellh);%
  \node[text=#6,inner sep=0pt] at ($(\ablx,\ablcy)+(0.5*\ablcellw,-0.5*\ablcellh)$) {\ablfont\ifnum#1=7\bfseries\fi #4};}%
\begin{tikzpicture}
\pgfmathsetlengthmacro{\ably}{-0*7*\ablcellh-0*\ablpanelsep}%
\node[anchor=south,inner sep=1pt] at ($(\abllabw,\ably)+(0.5*8*\ablcellw+0.5*\ablavgsep,0)$) {\abllabfont $\Delta$ mIoU (points)};
\node[anchor=east,inner sep=1pt] at ($(\abllabw,\ably)+(-1pt,-0.5*\ablcellh)$) {\abllabfont w/o image branch};
\ablcell{0}{0}{0}{-5.7}{FDDBC7}{black!93}
\ablcell{1}{0}{0}{-5.9}{FDD9C4}{black!93}
\ablcell{2}{0}{0}{-17.9}{CF5246}{black!93}
\ablcell{3}{0}{0}{-3.5}{FBE5D8}{black!93}
\ablcell{4}{0}{0}{-2.9}{FAE8DE}{black!93}
\ablcell{5}{0}{0}{-5.0}{FCDECD}{black!93}
\ablcell{6}{0}{0}{-1.9}{F9EEE7}{black!93}
\ablcell{7}{0}{0}{-6.1}{FCD7C2}{black!93}
\node[anchor=east,inner sep=1pt] at ($(\abllabw,\ably)+(-1pt,-1.5*\ablcellh)$) {\abllabfont RGB image branch};
\ablcell{0}{1}{0}{-1.4}{F9F0EB}{black!93}
\ablcell{1}{1}{0}{-4.2}{FCE2D2}{black!93}
\ablcell{2}{1}{0}{-0.9}{F8F2EF}{black!93}
\ablcell{3}{1}{0}{-2.6}{FAEAE1}{black!93}
\ablcell{4}{1}{0}{-1.0}{F8F2EF}{black!93}
\ablcell{5}{1}{0}{-1.3}{F8F1ED}{black!93}
\ablcell{6}{1}{0}{0.0}{F7F6F6}{black!93}
\ablcell{7}{1}{0}{-1.6}{F9EFE9}{black!93}
\node[anchor=east,inner sep=1pt] at ($(\abllabw,\ably)+(-1pt,-2.5*\ablcellh)$) {\abllabfont fusion to 1/4};
\ablcell{0}{2}{0}{-1.7}{F9EFE9}{black!93}
\ablcell{1}{2}{0}{-1.9}{F9EEE7}{black!93}
\ablcell{2}{2}{0}{-9.0}{F8BB9E}{black!93}
\ablcell{3}{2}{0}{-0.1}{F7F6F6}{black!93}
\ablcell{4}{2}{0}{-0.4}{F7F5F4}{black!93}
\ablcell{5}{2}{0}{-0.9}{F8F2EF}{black!93}
\ablcell{6}{2}{0}{-0.5}{F8F4F2}{black!93}
\ablcell{7}{2}{0}{-2.1}{F9EDE5}{black!93}
\node[anchor=east,inner sep=1pt] at ($(\abllabw,\ably)+(-1pt,-3.5*\ablcellh)$) {\abllabfont fusion to 1/2};
\ablcell{0}{3}{0}{-0.2}{F7F6F6}{black!93}
\ablcell{1}{3}{0}{-1.0}{F8F2EF}{black!93}
\ablcell{2}{3}{0}{-1.4}{F9F0EB}{black!93}
\ablcell{3}{3}{0}{0.0}{F6F7F7}{black!93}
\ablcell{4}{3}{0}{-0.2}{F7F6F6}{black!93}
\ablcell{5}{3}{0}{+0.1}{F6F7F7}{black!93}
\ablcell{6}{3}{0}{-0.1}{F7F6F6}{black!93}
\ablcell{7}{3}{0}{-0.4}{F7F5F4}{black!93}
\node[anchor=east,inner sep=1pt] at ($(\abllabw,\ably)+(-1pt,-4.5*\ablcellh)$) {\abllabfont w/o gate};
\ablcell{0}{4}{0}{-0.1}{F7F6F6}{black!93}
\ablcell{1}{4}{0}{-0.1}{F7F6F6}{black!93}
\ablcell{2}{4}{0}{-0.2}{F7F6F6}{black!93}
\ablcell{3}{4}{0}{0.0}{F6F7F7}{black!93}
\ablcell{4}{4}{0}{-0.1}{F7F6F6}{black!93}
\ablcell{5}{4}{0}{-0.1}{F7F6F6}{black!93}
\ablcell{6}{4}{0}{+0.1}{F6F7F7}{black!93}
\ablcell{7}{4}{0}{-0.1}{F7F6F6}{black!93}
\node[anchor=east,inner sep=1pt] at ($(\abllabw,\ably)+(-1pt,-5.5*\ablcellh)$) {\abllabfont last level only};
\ablcell{0}{5}{0}{-0.7}{F8F3F0}{black!93}
\ablcell{1}{5}{0}{-0.4}{F7F5F4}{black!93}
\ablcell{2}{5}{0}{-0.6}{F8F4F2}{black!93}
\ablcell{3}{5}{0}{+0.2}{F5F6F7}{black!93}
\ablcell{4}{5}{0}{-0.7}{F8F3F0}{black!93}
\ablcell{5}{5}{0}{-0.5}{F8F4F2}{black!93}
\ablcell{6}{5}{0}{-0.3}{F7F5F4}{black!93}
\ablcell{7}{5}{0}{-0.4}{F7F5F4}{black!93}
\node[anchor=east,inner sep=1pt] at ($(\abllabw,\ably)+(-1pt,-6.5*\ablcellh)$) {\abllabfont no GFM};
\ablcell{0}{6}{0}{-3.6}{FBE5D8}{black!93}
\ablcell{1}{6}{0}{-0.7}{F8F3F0}{black!93}
\ablcell{2}{6}{0}{-0.9}{F8F2EF}{black!93}
\ablcell{3}{6}{0}{+0.1}{F6F7F7}{black!93}
\ablcell{4}{6}{0}{-6.3}{FCD5BF}{black!93}
\ablcell{5}{6}{0}{-2.8}{FAE9DF}{black!93}
\ablcell{6}{6}{0}{-3.7}{FBE5D8}{black!93}
\ablcell{7}{6}{0}{-2.6}{FAEAE1}{black!93}
\pgfmathsetlengthmacro{\ably}{-1*7*\ablcellh-1*\ablpanelsep}%
\node[anchor=south,inner sep=1pt] at ($(\abllabw,\ably)+(0.5*8*\ablcellw+0.5*\ablavgsep,0)$) {\abllabfont $\Delta$ mBIoU (points)};
\node[anchor=east,inner sep=1pt] at ($(\abllabw,\ably)+(-1pt,-0.5*\ablcellh)$) {\abllabfont w/o image branch};
\ablcell{0}{0}{1}{-19.4}{C6413E}{white}
\ablcell{1}{0}{1}{-25.7}{870A24}{white}
\ablcell{2}{0}{1}{-28.3}{67001F}{white}
\ablcell{3}{0}{1}{-11.6}{F2A17F}{black!93}
\ablcell{4}{0}{1}{-5.0}{FCDECD}{black!93}
\ablcell{5}{0}{1}{-6.1}{FCD7C2}{black!93}
\ablcell{6}{0}{1}{-5.4}{FDDCC9}{black!93}
\ablcell{7}{0}{1}{-14.5}{E37E64}{black!93}
\node[anchor=east,inner sep=1pt] at ($(\abllabw,\ably)+(-1pt,-1.5*\ablcellh)$) {\abllabfont RGB image branch};
\ablcell{0}{1}{1}{-3.7}{FBE5D8}{black!93}
\ablcell{1}{1}{1}{-16.7}{D7634F}{black!93}
\ablcell{2}{1}{1}{-0.8}{F8F3F0}{black!93}
\ablcell{3}{1}{1}{-6.5}{FCD3BC}{black!93}
\ablcell{4}{1}{1}{-0.6}{F8F4F2}{black!93}
\ablcell{5}{1}{1}{-1.2}{F8F1ED}{black!93}
\ablcell{6}{1}{1}{-0.1}{F7F6F6}{black!93}
\ablcell{7}{1}{1}{-4.2}{FCE2D2}{black!93}
\node[anchor=east,inner sep=1pt] at ($(\abllabw,\ably)+(-1pt,-2.5*\ablcellh)$) {\abllabfont fusion to 1/4};
\ablcell{0}{2}{1}{-5.9}{FDD9C4}{black!93}
\ablcell{1}{2}{1}{-12.4}{EE9677}{black!93}
\ablcell{2}{2}{1}{-12.2}{EF9979}{black!93}
\ablcell{3}{2}{1}{-1.4}{F9F0EB}{black!93}
\ablcell{4}{2}{1}{-1.2}{F8F1ED}{black!93}
\ablcell{5}{2}{1}{-1.4}{F9F0EB}{black!93}
\ablcell{6}{2}{1}{-0.9}{F8F3F0}{black!93}
\ablcell{7}{2}{1}{-5.0}{FCDECD}{black!93}
\node[anchor=east,inner sep=1pt] at ($(\abllabw,\ably)+(-1pt,-3.5*\ablcellh)$) {\abllabfont fusion to 1/2};
\ablcell{0}{3}{1}{-0.6}{F8F4F2}{black!93}
\ablcell{1}{3}{1}{-5.9}{FDD9C4}{black!93}
\ablcell{2}{3}{1}{-1.8}{F9EEE7}{black!93}
\ablcell{3}{3}{1}{-0.2}{F7F5F4}{black!93}
\ablcell{4}{3}{1}{-0.4}{F7F5F4}{black!93}
\ablcell{5}{3}{1}{0.0}{F7F6F6}{black!93}
\ablcell{6}{3}{1}{-0.1}{F7F6F6}{black!93}
\ablcell{7}{3}{1}{-1.3}{F8F1ED}{black!93}
\node[anchor=east,inner sep=1pt] at ($(\abllabw,\ably)+(-1pt,-4.5*\ablcellh)$) {\abllabfont w/o gate};
\ablcell{0}{4}{1}{-0.4}{F7F5F4}{black!93}
\ablcell{1}{4}{1}{-0.7}{F8F3F0}{black!93}
\ablcell{2}{4}{1}{+0.1}{F6F7F7}{black!93}
\ablcell{3}{4}{1}{-0.2}{F7F6F6}{black!93}
\ablcell{4}{4}{1}{-0.2}{F7F6F6}{black!93}
\ablcell{5}{4}{1}{-0.2}{F7F6F6}{black!93}
\ablcell{6}{4}{1}{-0.1}{F7F6F6}{black!93}
\ablcell{7}{4}{1}{-0.2}{F7F5F4}{black!93}
\node[anchor=east,inner sep=1pt] at ($(\abllabw,\ably)+(-1pt,-5.5*\ablcellh)$) {\abllabfont last level only};
\ablcell{0}{5}{1}{-1.1}{F8F2EF}{black!93}
\ablcell{1}{5}{1}{-1.7}{F9EFE9}{black!93}
\ablcell{2}{5}{1}{-0.4}{F7F5F4}{black!93}
\ablcell{3}{5}{1}{+0.9}{ECF2F5}{black!93}
\ablcell{4}{5}{1}{+0.6}{EFF3F5}{black!93}
\ablcell{5}{5}{1}{-0.4}{F7F5F4}{black!93}
\ablcell{6}{5}{1}{-0.2}{F7F5F4}{black!93}
\ablcell{7}{5}{1}{-0.3}{F7F5F4}{black!93}
\node[anchor=east,inner sep=1pt] at ($(\abllabw,\ably)+(-1pt,-6.5*\ablcellh)$) {\abllabfont no GFM};
\ablcell{0}{6}{1}{-3.0}{FAE8DE}{black!93}
\ablcell{1}{6}{1}{-2.8}{FAE9DF}{black!93}
\ablcell{2}{6}{1}{-1.7}{F9EFE9}{black!93}
\ablcell{3}{6}{1}{-0.5}{F8F4F2}{black!93}
\ablcell{4}{6}{1}{-3.2}{FAE7DC}{black!93}
\ablcell{5}{6}{1}{-2.0}{F9EDE5}{black!93}
\ablcell{6}{6}{1}{-2.4}{FAEAE1}{black!93}
\ablcell{7}{6}{1}{-2.2}{F9EBE3}{black!93}
\pgfmathsetlengthmacro{\ably}{-2*7*\ablcellh-\ablpanelsep-2pt}%
\node[anchor=north east,rotate=\ablangle,inner sep=0pt] at ($(\abllabw,\ably)+(0.5*\ablcellw+0*\ablavgsep,0)$) {\abllabfont DFC2020};
\node[anchor=north east,rotate=\ablangle,inner sep=0pt] at ($(\abllabw,\ably)+(1.5*\ablcellw+0*\ablavgsep,0)$) {\abllabfont Sen1Floods11};
\node[anchor=north east,rotate=\ablangle,inner sep=0pt] at ($(\abllabw,\ably)+(2.5*\ablcellw+0*\ablavgsep,0)$) {\abllabfont AI4SmallFarms};
\node[anchor=north east,rotate=\ablangle,inner sep=0pt] at ($(\abllabw,\ably)+(3.5*\ablcellw+0*\ablavgsep,0)$) {\abllabfont HLS Burn Sc.};
\node[anchor=north east,rotate=\ablangle,inner sep=0pt] at ($(\abllabw,\ably)+(4.5*\ablcellw+0*\ablavgsep,0)$) {\abllabfont SA-crop-type};
\node[anchor=north east,rotate=\ablangle,inner sep=0pt] at ($(\abllabw,\ably)+(5.5*\ablcellw+0*\ablavgsep,0)$) {\abllabfont Cashew};
\node[anchor=north east,rotate=\ablangle,inner sep=0pt] at ($(\abllabw,\ably)+(6.5*\ablcellw+0*\ablavgsep,0)$) {\abllabfont Cloud-S2};
\node[anchor=north east,rotate=\ablangle,inner sep=0pt] at ($(\abllabw,\ably)+(7.5*\ablcellw+1*\ablavgsep,0)$) {\abllabfont \textbf{Average}};
\end{tikzpicture}%
\endgroup

%% file: references.bib
@inproceedings{croma,
  author = {Anthony Fuller and Koreen Millard and James R. Green},
  title = {{CROMA: Remote Sensing Representations with Contrastive Radar-Optical Masked Autoencoders}},
  booktitle = {Advances in Neural Information Processing Systems (NeurIPS)},
  year = {2023}
}

@inproceedings{mask2former,
  author = {Bowen Cheng and Ishan Misra and Alexander G. Schwing and Alexander Kirillov and Rohit Girdhar},
  title = {{Masked-attention Mask Transformer for Universal Image Segmentation}},
  booktitle = {IEEE/CVF Conference on Computer Vision and Pattern Recognition (CVPR)},
  year = {2022}
}

@inproceedings{dpt,
  author = {René Ranftl and Alexey Bochkovskiy and Vladlen Koltun},
  title = {{Vision Transformers for Dense Prediction}},
  booktitle = {IEEE/CVF International Conference on Computer Vision (ICCV)},
  year = {2021}
}

@article{pangaea,
  author = {Valerio Marsocci and Yuru Jia and Georges Le Bellier and others},
  title = {{PANGAEA: A Global and Inclusive Benchmark for Geospatial Foundation Models}},
  journal = {IEEE Geoscience and Remote Sensing Magazine},
  year = {2025}
}

@article{cryobench,
  author = {Saurabh Kaushik and Lalit Maurya and Beth Tellman and others},
  title = {{Cryo-Bench: Benchmarking Foundation Models for Cryosphere Mapping}},
  journal = {arXiv preprint arXiv:2603.01576},
  year = {2026}
}

@article{prithvi,
  author = {Johannes Jakubik and Sujit Roy and C. E. Phillips and others},
  title = {{Foundation Models for Generalist Geospatial Artificial Intelligence}},
  journal = {arXiv preprint arXiv:2310.18660},
  year = {2023}
}

@inproceedings{segformer,
  author = {Enze Xie and Wenhai Wang and Zhiding Yu and others},
  title = {{SegFormer: Simple and Efficient Design for Semantic Segmentation with Transformers}},
  booktitle = {Advances in Neural Information Processing Systems (NeurIPS)},
  year = {2021}
}

@inproceedings{weft,
  author = {Yanguang Sun and Chao Wang and Jian Yang and Lei Luo},
  title = {{Small but Mighty: Dynamic Wavelet Expert-Guided Fine-Tuning of Large-Scale Models for Optical Remote Sensing Object Segmentation}},
  booktitle = {AAAI Conference on Artificial Intelligence (AAAI)},
  year = {2026}
}

@inproceedings{bisenet,
  author = {Changqian Yu and Jingbo Wang and Chao Peng and others},
  title = {{BiSeNet: Bilateral Segmentation Network for Real-time Semantic Segmentation}},
  booktitle = {European Conference on Computer Vision (ECCV)},
  year = {2018}
}

@inproceedings{dgf,
  author = {Huikai Wu and Shuai Zheng and Junge Zhang and Kaiqi Huang},
  title = {{Fast End-to-End Trainable Guided Filter}},
  booktitle = {IEEE/CVF Conference on Computer Vision and Pattern Recognition (CVPR)},
  year = {2018}
}

@inproceedings{boxes2pixels,
  author = {Camile Lendering and Erkut Akdag and Egor Bondarev},
  title = {{Boxes2Pixels: Learning Defect Segmentation from Noisy SAM Masks}},
  booktitle = {IEEE/CVF Conference on Computer Vision and Pattern Recognition (CVPR)},
  year = {2026}
}

@article{geofmvhr,
  author = {Kshitij Raj Sharma and Pierre Adorni and Minh-Tan Pham and Dirk Tiede and Sébastien Lefèvre},
  title = {{When GeoFMs Meet VHR: Benchmarking Foundation Models on Very High Resolution Earth Observation Imagery}},
  journal = {arXiv preprint arXiv:2611.08003},
  year = {2026}
}

@article{remoteclip,
  author = {Fan Liu and Delong Chen and Zhangqingyun Guan and others},
  title = {{RemoteCLIP: A Vision Language Foundation Model for Remote Sensing}},
  journal = {IEEE Transactions on Geoscience and Remote Sensing},
  year = {2024}
}

@article{vitmatte,
  author = {Jingfeng Yao and Xinggang Wang and Shusheng Yang and Baoyuan Wang},
  title = {{ViTMatte: Boosting Image Matting with Pretrained Plain Vision Transformers}},
  journal = {Information Fusion},
  year = {2024}
}

@inproceedings{pointrend,
  author = {Alexander Kirillov and Yuxin Wu and Kaiming He and Ross Girshick},
  title = {{PointRend: Image Segmentation as Rendering}},
  booktitle = {IEEE/CVF Conference on Computer Vision and Pattern Recognition (CVPR)},
  year = {2020}
}

@article{unet,
  author = {Olaf Ronneberger and Philipp Fischer and Thomas Brox},
  title = {{U-Net: Convolutional Networks for Biomedical Image Segmentation}},
  journal = {arXiv preprint arXiv:1505.04597},
  year = {2015}
}

@article{sam2unext,
  author = {Xinyu Xiong and Zihuang Wu and Lei Zhang and others},
  title = {{SAM2-UNeXT: An Improved High-Resolution Baseline for Adapting Foundation Models to Downstream Segmentation Tasks}},
  journal = {arXiv preprint arXiv:2508.03566},
  year = {2025}
}

@article{hong2026survey,
  author = {Danfeng Hong and Chenyu Li and Xuyang Li and Gustau Camps-Valls and Jocelyn Chanussot},
  title = {{Foundation Models in Remote Sensing: Evolving from Unimodality to Multimodality}},
  journal = {IEEE Geoscience and Remote Sensing Magazine},
  year = {2026}
}

@inproceedings{terramind,
  author = {Johannes Jakubik and Felix Yang and Benedikt Blumenstiel and others},
  title = {{TerraMind: Large-Scale Generative Multimodality for Earth Observation}},
  booktitle = {IEEE/CVF International Conference on Computer Vision (ICCV)},
  year = {2025}
}

@inproceedings{vitadapter,
  author = {Zhe Chen and Yuchen Duan and Wenhai Wang and others},
  title = {{Vision Transformer Adapter for Dense Predictions}},
  booktitle = {International Conference on Learning Representations (ICLR)},
  year = {2023}
}

@inproceedings{upernet,
  author = {Tete Xiao and Yingcheng Liu and Bolei Zhou and Yuning Jiang and Jian Sun},
  title = {{Unified Perceptual Parsing for Scene Understanding}},
  booktitle = {European Conference on Computer Vision (ECCV)},
  year = {2018}
}

@article{vit,
  author = {Alexey Dosovitskiy and Lucas Beyer and Alexander Kolesnikov and others},
  title = {{An Image is Worth 16x16 Words: Transformers for Image Recognition at Scale}},
  journal = {arXiv preprint arXiv:2010.11929},
  year = {2020}
}

@inproceedings{boundaryiou,
  author = {Bowen Cheng and Ross Girshick and Piotr Dollár and Alexander C. Berg and Alexander Kirillov},
  title = {{Boundary IoU: Improving Object-Centric Image Segmentation Evaluation}},
  booktitle = {IEEE/CVF Conference on Computer Vision and Pattern Recognition (CVPR)},
  year = {2021}
}

@article{dofa,
  author = {Zhitong Xiong and Yi Wang and Fahong Zhang and others},
  title = {{Neural Plasticity-Inspired Multimodal Foundation Model for Earth Observation}},
  journal = {arXiv preprint arXiv:2403.15356},
  year = {2024}
}

@article{exemplar,
  author = {Michal Průšek and Adam Novozámský and Filip Šroubek},
  title = {{Exemplar: Few-Shot Biomedical Segmentation That Fits in Seconds}},
  journal = {arXiv preprint arXiv:2609.03080},
  year = {2026}
}

@inproceedings{olmoearth,
  author = {Henry Herzog and Favyen Bastani and Yawen Zhang and others},
  title = {{OlmoEarth: Stable Latent Image Modeling for Multimodal Earth Observation}},
  booktitle = {IEEE/CVF Conference on Computer Vision and Pattern Recognition (CVPR)},
  year = {2026}
}

@article{olmoearth13,
  author = {Gabriel Tseng and Favyen Bastani and Patrick Alan Johnson and others},
  title = {{OlmoEarth v1.3: Embeddings}},
  journal = {arXiv preprint arXiv:2610.32294},
  year = {2026}
}

@inproceedings{sen1floods11,
  author = {Derrick Bonafilia and Beth Tellman and Tyler Anderson and Erica Issenberg},
  title = {{Sen1Floods11: A Georeferenced Dataset to Train and Test Deep Learning Flood Algorithms for Sentinel-1}},
  booktitle = {IEEE/CVF Conference on Computer Vision and Pattern Recognition Workshops (CVPRW)},
  pages = {835--845},
  year = {2020}
}

@article{dfc2020,
  author = {Naoto Yokoya and Pedram Ghamisi and Ronny Haensch and Michael Schmitt},
  title = {{2020 IEEE GRSS Data Fusion Contest: Global Land Cover Mapping With Weak Supervision}},
  journal = {IEEE Geoscience and Remote Sensing Magazine},
  volume = {8}, number = {1}, pages = {154--157},
  year = {2020}
}

@article{ai4smallfarms,
  author = {Claudio Persello and Jeroen Grift and Xinyan Fan and others},
  title = {{AI4SmallFarms: A Dataset for Crop Field Delineation in Southeast Asian Smallholder Farms}},
  journal = {IEEE Geoscience and Remote Sensing Letters},
  volume = {20}, pages = {1--5},
  year = {2023}
}

@inproceedings{geobench,
  title   = {{GEO-Bench}: Toward Foundation Models for Earth Monitoring},
  author  = {Lacoste, Alexandre and Lehmann, Nils and Rodriguez, Pau and Sherwin, Evan David and Kerner, Hannah and L{\"u}tjens, Bj{\"o}rn and Irvin, Jeremy Andrew and Dao, David and Alemohammad, Hamed and Drouin, Alexandre and Gunturkun, Mehmet and Huang, Gabriel and Vazquez, David and Newman, Dava and Bengio, Yoshua and Ermon, Stefano and Zhu, Xiao Xiang},
  booktitle = {Advances in Neural Information Processing Systems (NeurIPS), Datasets and Benchmarks Track},
  year = {2023}
}

@article{geoevalharness,
  title   = {geo-eval-harness: An Evaluation Harness for Geospatial Foundation Models},
  author  = {Lehmann, Nils and Robinson, Caleb and Corley, Isaac and Marcus, Jennifer and
             Becker-Reshef, Inbal and Lavista Ferres, Juan M. and Kerner, Hannah},
  journal = {arXiv preprint arXiv:2611.33990},
  year    = {2026}
}

@inproceedings{beit,
  title     = {{BEiT}: {BERT} Pre-Training of Image Transformers},
  author    = {Bao, Hangbo and Dong, Li and Piao, Songhao and Wei, Furu},
  booktitle = {International Conference on Learning Representations (ICLR)},
  year      = {2022}
}

@inproceedings{mae,
  title     = {Masked Autoencoders Are Scalable Vision Learners},
  author    = {He, Kaiming and Chen, Xinlei and Xie, Saining and Li, Yanghao and
               Doll{\'a}r, Piotr and Girshick, Ross},
  booktitle = {IEEE/CVF Conference on Computer Vision and Pattern Recognition (CVPR)},
  pages     = {16000--16009},
  year      = {2022}
}

@inproceedings{vitdet,
  title     = {Exploring Plain Vision Transformer Backbones for Object Detection},
  author    = {Li, Yanghao and Mao, Hanzi and Girshick, Ross and He, Kaiming},
  booktitle = {European Conference on Computer Vision (ECCV)},
  pages     = {280--296},
  year      = {2022}
}

@article{ndwi,
  title   = {The use of the Normalized Difference Water Index ({NDWI}) in the
             delineation of open water features},
  author  = {McFeeters, S. K.},
  journal = {International Journal of Remote Sensing},
  volume  = {17},
  number  = {7},
  pages   = {1425--1432},
  year    = {1996}
}

@incollection{nbr,
  title     = {Landscape Assessment ({LA}): Sampling and Analysis Methods},
  author    = {Key, Carl H. and Benson, Nathan C.},
  booktitle = {{FIREMON}: Fire Effects Monitoring and Inventory System},
  publisher = {USDA Forest Service, Rocky Mountain Research Station},
  note      = {Gen. Tech. Rep. RMRS-GTR-164-CD},
  year      = {2006}
}

@article{copernicusbench,
  author  = {Yi Wang and Zhitong Xiong and Chenying Liu and Adam J. Stewart and Thomas Dujardin and Nikolaos Ioannis Bountos and Angelos Zavras and Franziska Gerken and Ioannis Papoutsis and Laura Leal-Taix{\'e} and Xiao Xiang Zhu},
  title   = {{Towards a Unified Copernicus Foundation Model for Earth Vision}},
  journal = {arXiv preprint arXiv:2503.11849},
  year    = {2025}
}

@article{cloudsen12plus,
  author  = {Aybar, Cesar and Bautista, Lesly and Montero, David and Contreras, Julio and Ayala, Daryl and Prudencio, Fernando and Loja, Jhomira and Ysuhuaylas, Luis and Herrera, Fernando and Gonzales, Karen and others},
  title   = {{CloudSEN12+: The Largest Dataset of Expert-Labeled Pixels for Cloud and Cloud Shadow Detection in Sentinel-2}},
  journal = {Data in Brief},
  year    = {2024}
}
